\documentclass[11pt]{article}

\usepackage[utf8]{inputenc}
\usepackage[T1]{fontenc}
\usepackage[margin=1in]{geometry}
\usepackage{amsmath,amssymb}
\usepackage{graphicx}
\usepackage{booktabs}
\usepackage{float}
\usepackage{caption}
\usepackage{microtype}
\usepackage{authblk}
\usepackage{parskip}
\usepackage[numbers]{natbib}
\usepackage[hidelinks]{hyperref}
\usepackage{url}
\usepackage{tikz}
\usetikzlibrary{arrows.meta,positioning}

\graphicspath{{figures/}}

\title{FARO: Detecting Errors in Written Medical Answers from a Language Model's Final-Token Activations}
\author{Dr.\ Joe Logan, Dr.\ Alastair MacKinlay, \\
  Dr.\ Bassam Nuseibeh and Dr.\ Jonathan Claydon}
\affil{Correspondence: Joe Logan, \texttt{hello@jlgn.io}}
\date{}

\begin{document}
\maketitle

\begin{abstract}
Language models state wrong medical answers as confidently as right ones, which
leaves a reader little to go on. We show that a model's internal activity separates
the two better than its outputs do. FARO (Final-token Activation Risk Output) reads
the activations of one layer at the last token of a finished answer and returns the
risk that the answer is wrong. It is a single weighted sum, trained only on whether
past answers were right or wrong, and it adds microseconds to a response. In a single
final test on 1,011 written answers to medical exam questions from Qwen2.5-7B-Instruct,
FARO reaches an AUROC of 0.820, compared with 0.681 for the strongest baseline built from
token probabilities (difference 0.139, 95 percent interval 0.100 to 0.178). On the 1,429
validation answers used for the detailed comparisons, the scores are 0.830 and 0.729, and
the model's stated confidence scores 0.603. The advantage extends to confident errors, which are
the hardest to notice. When the model gave the same answer in all ten samples, that
answer was still wrong 49 percent of the time; on these cases FARO scores 0.804 and
token probabilities 0.627. FARO's risk percentages
stay close to observed error rates. Applied
unchanged outside medicine, FARO scores 0.803 on science, where it keeps its full
lead, and 0.876 on general knowledge, where it is level with token probabilities.
Combined with a much larger model acting as judge, it raises that judge from 0.853
to 0.879. The evaluation covers short, automatically marked answers from one model.
Within that scope, the results support reading a model's internal state as a fast
and independent signal of error that complements existing checks.
\end{abstract}

\section{Introduction}

A language model that recommends the wrong dose does so in the same tone as one that
recommends the right dose. This is the central difficulty with using such models in
medicine: the errors that matter most are the ones that read well. Medical question
answering has improved quickly \citep{singhal2022clinical}, yet models still produce
confident falsehoods in this domain \citep{pal2023medhalt}. Reducing the harm from
those errors starts with knowing which answers to doubt.

The usual signals come from the model's outputs. We can read the probability it
assigned to its own words, ask it how sure it is, sample several answers and check
whether they agree, or pass the answer to a second model to judge. The first three
share a blind spot, because they all measure how settled the model is on its answer.
An error that the model makes confidently and consistently passes straight through
them. A second model can catch such an error, but it has to be hosted and run
alongside the first.

The model's internal state offers another route. Simple classifiers trained on hidden
activations can predict whether an answer is correct
\citep{azaria2023internal,kadavath2022know,orgad2024know}, including in medicine
\citep{vankadaru2026readable}. We build on that finding and ask how much such a
reading adds in practice, when it is compared with strong versions of the
alternatives and tested on written answers of the kind people actually read.

Our detector, FARO, reads a single activation vector from one layer at the last token
of the finished answer and returns the risk that the answer is wrong. In use it sees
no text, no probabilities and no known answer. We make three contributions:

\begin{enumerate}
\item \textbf{A clear gain on written medical answers.} In a final test run once, FARO
  scores 0.820, compared with 0.681 for a trained combination of token probabilities,
  entropies and answer length. On validation answers it also leads every other signal
  taken from the model's own output, including repeated sampling and asking the model to
  judge itself.
\item \textbf{Detection of confident errors.} FARO keeps most of its accuracy on the
  answers the model seemed surest of, whether that is measured by its stated
  confidence, its token probabilities or its agreement across ten samples.
\item \textbf{Evidence of what FARO reads.} FARO can assess answers that the model did
  not write, which shows that it responds to the answer itself and not only to how the
  model behaves while writing. It also improves a larger judge and carries over, unchanged, to
  subjects it was not trained on.
\end{enumerate}

\section{Related work}

\paragraph{Uncertainty from outputs.}
Neural networks are often miscalibrated \citep{guo2017calibration}, and language
models can be asked for their confidence directly, with mixed results
\citep{lin2022teaching,tian2023just,xiong2024express}. \citet{kadavath2022know}
show that large models can estimate whether their own answers are true. Semantic
entropy \citep{kuhn2023semantic,farquhar2024semantic} samples several answers,
groups them by meaning and measures the spread, which separates uncertainty over
meaning from uncertainty over wording at the price of repeated generation. A separate model can also be used to judge an answer \citep{zheng2023judge}. We compare
FARO with a version of each of these approaches.

\paragraph{Correctness from internal states.}
Linear classifiers have long been used to ask what a layer represents
\citep{alain2016probes}. \citet{azaria2023internal} trained one to tell true
statements from false ones, \citet{burns2023latent} found truth-related directions
without labels, and \citet{marks2024geometry} described linear structure separating
true from false statements. \citet{orgad2024know} showed that the signal is
concentrated at particular tokens of the answer and that detectors transfer poorly
between datasets. \citet{kossen2024sep} predict semantic entropy from hidden
states, and \citet{kumaran2026errors} find an evaluative signal just after the
answer that carries information beyond token probabilities, in a study that
includes the 7B model we use. Other authors stress the need for controls when interpreting such classifiers
\citep{hewitt2019control,levinstein2023lie}, and we therefore include shuffled labels
and text-only baselines.

\paragraph{Transfer.}
Whether one detector serves many subjects is contested. Probes are sensitive to
their training domain \citep{chwang2024androids}, and classifiers built on
hallucination-associated neurons drop sharply across domains
\citep{vaddi2026neurons}. Training on many datasets improves transfer
\citep{liu2024universal}, as does a finer labelling scheme
\citep{bhandari2026probes}. \citet{hussain2026parallax} show that some reported
success comes from benchmarks that place the known answer in the prompt, where a
text-only baseline can find it. In our main experiments the known answer is never shown to the model.

\paragraph{Medicine and other high-stakes domains.}
\citet{hardy2024rextrust} use hidden states to score findings in generated
radiology reports. \citet{wang2026confidently} find that probes keep their
advantage on confidently wrong financial answers. The closest study to ours is
\citet{vankadaru2026readable}, who fit the same kind of classifier to four
open models on medical question sets, reading the activations just before the
answer begins. They report AUROC between 0.77 and 0.86, ahead of raw token
probability and entropy, and then show that steering the same neurons does not
reliably change the answers. We extend that work in four ways: we compare against a trained probability baseline,
take the reading after the answer instead of before it, and test the detector on
confident errors and on answers the model did not write.

\section{Method}

\subsection{The detector}

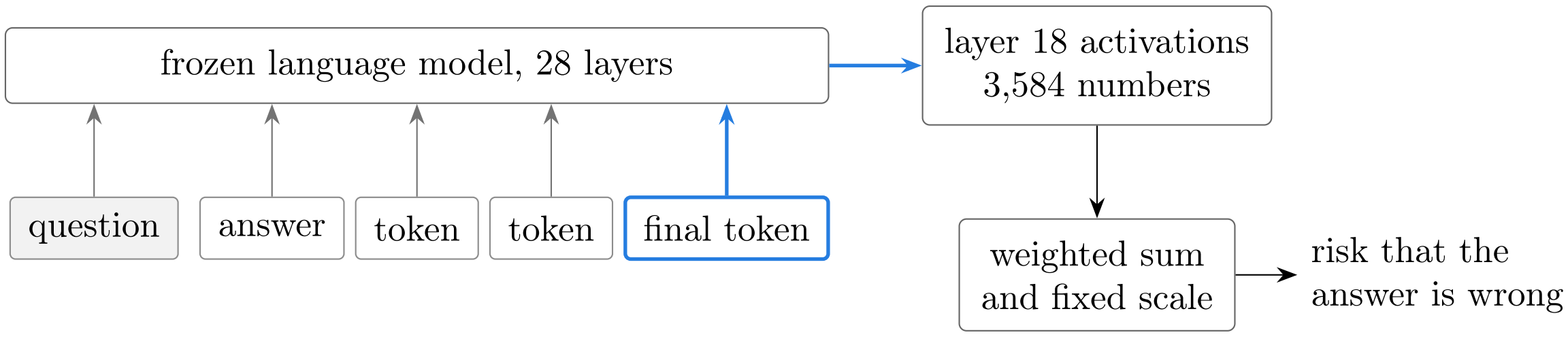
\begin{figure}[t]
\centering
\begin{tikzpicture}[font=\small, >={Stealth[length=2mm]},
  tok/.style={draw=black!45, rounded corners=1.5pt, minimum height=6mm, inner xsep=5pt, fill=white},
  box/.style={draw=black!60, rounded corners=2pt, align=center, inner sep=6pt}]
\node[tok, fill=black!5] (q) {question};
\node[tok, right=2mm of q] (a1) {answer};
\node[tok, right=1mm of a1] (a2) {token};
\node[tok, right=1mm of a2] (a3) {token};
\node[tok, right=1mm of a3, draw={rgb,255:red,37;green,125;blue,224}, line width=1pt] (a4) {final token};
\node[box, above=9mm of a2, minimum width=80mm] (m) {frozen language model, 28 layers};
\node[box, right=9mm of m] (h) {layer 18 activations\\3,584 numbers};
\node[box, below=9mm of h] (s) {weighted sum\\and fixed scale};
\node[right=6mm of s, align=left] (r) {risk that the\\answer is wrong};
\draw[->, black!55] (q.north) -- (q.north |- m.south);
\draw[->, black!55] (a1.north) -- (a1.north |- m.south);
\draw[->, black!55] (a2.north) -- (a2.north |- m.south);
\draw[->, black!55] (a3.north) -- (a3.north |- m.south);
\draw[->, line width=1pt, draw={rgb,255:red,37;green,125;blue,224}] (a4.north) -- (a4.north |- m.south);
\draw[->, line width=1pt, draw={rgb,255:red,37;green,125;blue,224}] (m) -- (h);
\draw[->] (h) -- (s);
\draw[->] (s) -- (r);
\end{tikzpicture}
\caption{FARO. The model writes its answer as usual and none of its weights
change. FARO reads one layer at the last token of the answer and converts a
weighted sum of the activations into a risk.}
\label{fig:faro}
\end{figure}

Let $h \in \mathbb{R}^{3584}$ be the output of one transformer layer at the last
token of a finished answer. FARO standardizes each component with the training
mean $\mu$ and standard deviation $\sigma$ and computes
\begin{equation}
s = w^{\top}\frac{h - \mu}{\sigma} + b,
\qquad
\mathrm{risk} = \frac{1}{1 + e^{-(\alpha s + \beta)}},
\end{equation}
where $w$ and $b$ come from an L2-regularized logistic regression
\citep{pedregosa2011sklearn} fitted to right and wrong labels. The numbers $\alpha$ and
$\beta$ set the scale of the risk and are fitted on cross-validated training scores, so
they never see the evaluation data. We use the score $s$ to rank answers and the risk
to describe a single answer. The two are evaluated separately, because a detector can
rank answers well and still quote misleading percentages.

The language model itself is not modified and generates its answer as normal. Once the
activation is available, FARO's own arithmetic takes about two microseconds.

\subsection{Choosing where to read}

The layer, the reading position and the regularization strength were chosen by
five-fold cross-validation on training answers only. We considered layers 12 to
27 (numbered from 0), five strengths, and three positions: just before the first
token of the answer, at its last token, and at the end-of-answer mark that
follows. The best combination was layer 18 at the last token (Figure~\ref{fig:layers}). We then
fitted the detector once on all training answers and froze it.

\subsection{Baselines}
\label{sec:baselines}

\begin{itemize}
\item \textbf{Token probabilities.} The average, total and lowest log-probability
  of the answer's tokens, and a \emph{trained} version that combines these with
  answer length, the probabilities of the first token and of the end-of-answer
  mark, and the token entropies. Logistic regression and small boosted trees were
  tried with two feature sets, and the best by cross-validation on training
  answers (trees with the wider set) became the main baseline. It received the
  same labels as FARO.
\item \textbf{Stated confidence.} After answering, the model is asked how
  confident it is from 0 to 100.
\item \textbf{Sampling.} Ten answers are drawn at temperature 1 and grouped by
  meaning by a second model, and the entropy of the groups is the score, in the
  manner of semantic entropy \citep{kuhn2023semantic}.
\item \textbf{Text only.} Two classifiers that see the question and answer but
  nothing from the model: one on word and character counts, and one on
  embeddings from MedCPT \citep{jin2023medcpt}. They test whether FARO merely
  recognizes hard topics or odd phrasing.
\item \textbf{Judges.} The same model asked whether the answer is correct, in the
  same conversation and in a new one, and gpt-oss-20b \citep{openai2025gptoss}
  asked for the probability that it is correct. No judge sees the known answer.
\end{itemize}

\section{Experimental setup}

\paragraph{Model.}
All answers come from Qwen2.5-7B-Instruct \citep{qwen2024qwen25} with 8-bit
weights, run locally with greedy decoding. The model was instructed to reply with only the answer, in ten words or fewer, and its
median answer is four words long.

\paragraph{Questions.}
Medical questions come from MedQA \citep{jin2020medqa} and MedMCQA
\citep{pal2022medmcqa}. Both are multiple-choice sets, so we removed the options
and used a rule, written before any detector was scored, to drop questions that
no longer made sense without them (Appendix~\ref{app:setup}). We drew 6,000
training and 1,500 validation questions. Questions that closely resembled one in another split were removed. A further 1,057
questions, taken from the test and validation splits of the original datasets, were held
back as a final test set.

\paragraph{Marking.}
An answer whose words match the known answer counts as right. The rest were marked
right, wrong or unclear by gpt-oss-20b, which saw the question, the known answer
and the model's answer, but no probability and no FARO score. Unclear answers,
such as a different answer that would also be correct, were left out. This gave
5,699 training answers (70.9 percent wrong), 1,429 validation answers (69.4
percent wrong) and 1,011 test answers (75.4 percent wrong). Exam questions are hard for a model of this size once the options are removed, which
makes this a demanding test with many errors to find.

\paragraph{Evaluation.}
The main measure is AUROC: the chance that a randomly chosen wrong answer is
scored as riskier than a randomly chosen right one, where 0.5 is guessing.
Intervals are 95 percent bootstrap intervals over 2,000 resamples of the
questions, and differences are paired on the same resamples. The main comparison,
FARO against the trained probability baseline on validation answers, was fixed in
advance and run once. The remaining analyses of these answers are secondary. The test
questions were then answered, marked and scored a single time, with the detector, the
baseline, the marking rules and the cut-offs already fixed.

\section{Results}

\subsection{Where the signal is}

\begin{figure}[t]
\centering
\includegraphics[width=0.92\linewidth]{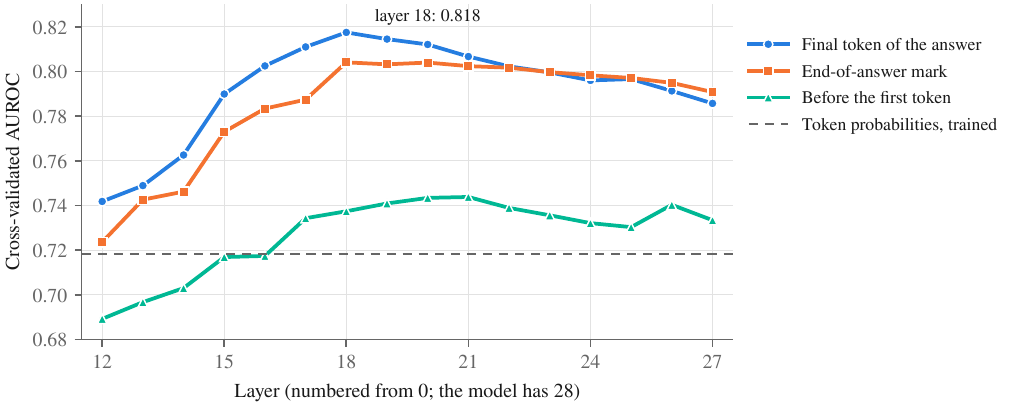}
\caption{Cross-validated AUROC on the 5,699 training answers by layer and reading
position, using the best regularization strength at each layer. The dashed line is
the trained token-probability baseline.}
\label{fig:layers}
\end{figure}

Most of the signal appears only once the answer has been written. In cross-validation
on the training answers, a reading taken just before the answer begins scores at best
0.744, which is only a little above the 0.718 of the trained token probabilities. At the
final token of the answer the score rises to 0.818, and at the position after it the
score is 0.804 (Figure~\ref{fig:layers}). This agrees with earlier evidence that the
signal is concentrated at the answer tokens \citep{orgad2024know}. The signal is
strongest at layer 18, about two thirds of the way through the network, and stays well
above the baseline at every later layer. When the labels are shuffled, the same
procedure scores between 0.486 and 0.519, which is no better than chance.

\subsection{Final test}
\label{sec:final}

\begin{table}[t]
\centering\small
\caption{Final test: ranking 1,011 answers to held-back questions, 75.4 percent of them
wrong. The last column is the difference from the main baseline.}
\label{tab:test}
\begin{tabular}{lcc}
\toprule
 & AUROC (95\% interval) & Difference (95\% interval) \\
\midrule
\textbf{FARO} & \textbf{0.820} (0.789 to 0.851) & $+0.139$ ($+0.100$ to $+0.178$) \\
Token probabilities, trained (main baseline) & 0.681 (0.643 to 0.719) & \\
Total token probability & 0.658 (0.620 to 0.696) & $-0.023$ ($-0.049$ to $+0.000$) \\
Lowest token probability & 0.655 (0.615 to 0.694) & $-0.026$ ($-0.058$ to $+0.003$) \\
Average token probability & 0.641 (0.600 to 0.680) & $-0.040$ ($-0.065$ to $-0.015$) \\
\midrule
FARO with trained token probabilities & 0.821 (0.792 to 0.850) & $+0.140$ ($+0.106$ to $+0.175$) \\
\bottomrule
\end{tabular}
\end{table}

On the held-back questions FARO scored 0.820 and the trained token probabilities 0.681, a
lead of 0.139 (Table~\ref{tab:test}). FARO's score is close to the 0.830 it reached on the
validation answers. The lead is wider than the 0.100 seen there because the token
probabilities scored lower, not because FARO scored higher. FARO led on both question
sources, with 0.825 against 0.702 on MedMCQA and 0.776 against 0.614 on MedQA. The sections
that follow use the validation answers to examine where this advantage comes from.

\subsection{Written medical answers in detail}

\begin{table}[t]
\centering\small
\caption{Ranking 1,429 validation answers, 69.4 percent of them wrong. The last
column is the difference from the main baseline.}
\label{tab:main}
\begin{tabular}{lcc}
\toprule
 & AUROC (95\% interval) & Difference (95\% interval) \\
\midrule
\textbf{FARO} & \textbf{0.830} (0.807 to 0.852) & $+0.100$ ($+0.074$ to $+0.128$) \\
Token probabilities, trained (main baseline) & 0.729 (0.702 to 0.757) & \\
Total token probability & 0.699 (0.670 to 0.728) & $-0.030$ ($-0.048$ to $-0.013$) \\
Average token probability & 0.693 (0.665 to 0.722) & $-0.036$ ($-0.055$ to $-0.018$) \\
Lowest token probability & 0.684 (0.655 to 0.714) & $-0.045$ ($-0.067$ to $-0.023$) \\
Text only, embeddings & 0.649 (0.618 to 0.680) & $-0.081$ ($-0.116$ to $-0.047$) \\
Text only, word counts & 0.642 (0.612 to 0.672) & $-0.088$ ($-0.124$ to $-0.051$) \\
Stated confidence & 0.603 (0.578 to 0.628) & $-0.126$ ($-0.160$ to $-0.092$) \\
\midrule
FARO with trained token probabilities & 0.836 (0.814 to 0.858) & $+0.107$ ($+0.084$ to $+0.130$) \\
\bottomrule
\end{tabular}
\end{table}

FARO outperforms every signal taken from the model's own output (Table~\ref{tab:main}).
It leads the main baseline by 0.100, with an interval well clear of zero. Adding the
token probabilities to FARO raises its score only from 0.830 to 0.836, which suggests
that most of the information they carry is already present in the activations.

This lead is consistent across different kinds of question. In cross-validation on the
training answers, FARO stayed ahead on questions unlike any other in the set, on answer
wordings it had not seen before, on both question sources and at every answer length
(Appendix~\ref{app:sub}).

\begin{figure}[t]
\centering
\includegraphics[width=0.95\linewidth]{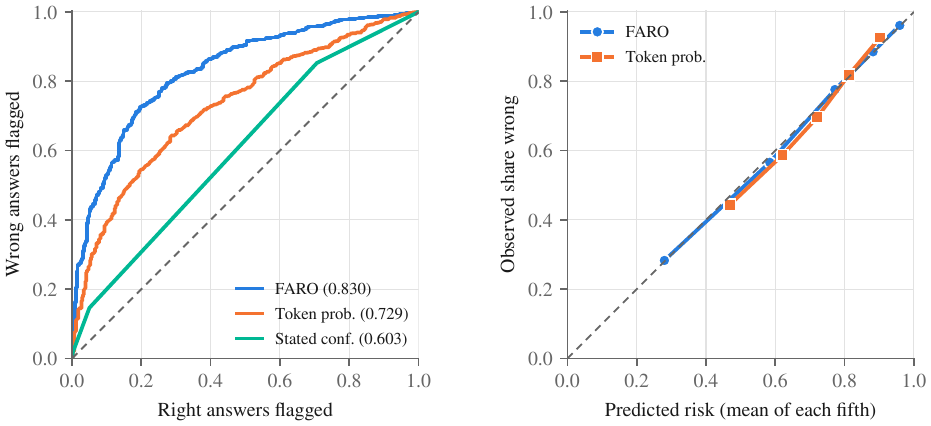}
\caption{Validation answers. Left: share of wrong answers flagged against share of
right answers flagged, with AUROC in the key. Right: predicted risk against the
observed share wrong, in five equal groups ordered by risk.}
\label{fig:roc}
\end{figure}

FARO's percentages are accurate as well as its ranking (Figure~\ref{fig:roc}, right). When
the answers are divided into five equal groups from safest to riskiest, FARO predicts
that 28, 58, 77, 88 and 96 percent will be wrong, and 28, 57, 78, 88 and 96 percent are.
The error rate in the safest group is 28 percent, compared with 69 percent overall and
44 percent in the safest group chosen by token probabilities. In the final test, where the
model was wrong more often, FARO predicted 35, 65, 80, 90 and 96 percent, and 38, 67, 84, 92
and 96 percent were wrong.

\begin{table}[t]
\centering\small
\caption{FARO used as a flag. Each cut-off was set on the training answers to reach the
target sensitivity, then applied unchanged to the final test and validation answers. A
positive is a flagged answer, and a true positive is a flagged answer that was wrong.}
\label{tab:cutoffs}
\setlength{\tabcolsep}{4.5pt}
\begin{tabular}{llcccccccc}
\toprule
 & & \multicolumn{4}{c}{Final test (1,011)} & \multicolumn{4}{c}{Validation (1,429)} \\
\cmidrule(lr){3-6}\cmidrule(lr){7-10}
Target & Signal & Sens. & Spec. & PPV & NPV & Sens. & Spec. & PPV & NPV \\
\midrule
80\% & FARO & 82\% & \textbf{64\%} & 88\% & 54\% & 80\% & \textbf{72\%} & 87\% & 61\% \\
 & Token prob. & 84\% & 36\% & 80\% & 42\% & 80\% & 47\% & 77\% & 51\% \\
90\% & FARO & 90\% & \textbf{51\%} & 85\% & 62\% & 88\% & \textbf{58\%} & 82\% & 67\% \\
 & Token prob. & 92\% & 19\% & 78\% & 44\% & 90\% & 28\% & 74\% & 54\% \\
95\% & FARO & 95\% & \textbf{35\%} & 82\% & 69\% & 93\% & \textbf{43\%} & 79\% & 72\% \\
 & Token prob. & 96\% & 13\% & 77\% & 50\% & 94\% & 17\% & 72\% & 56\% \\
\bottomrule
\end{tabular}
\end{table}

In practice a risk score is often used as a flag, so we also tested FARO at fixed cut-offs
(Table~\ref{tab:cutoffs}). With the cut-off set for a sensitivity of 80 percent, FARO reached
a sensitivity of 82 percent and a specificity of 64 percent in the final test, compared with
84 and 36 percent for token probabilities. FARO therefore caught almost as many wrong answers
with far fewer false positives, 89 compared with 160 among the 249 right answers. The
validation answers show the same pattern, with a specificity of 72 percent against 47 at equal
sensitivity (difference 25 points, 20 to 30). The positive and negative predictive values (PPV
and NPV) also depend on how often the model is wrong, which was 75 percent of the time in the
final test and 69 percent in validation.

\subsection{Confident errors}
\label{sec:confident}

\begin{table}[t]
\centering\small
\caption{Validation answers on which the model appeared certain, by three measures.
The last two columns give the share wrong in the quarter of each group that FARO
rated safest and riskiest.}
\label{tab:confident}
\setlength{\tabcolsep}{5pt}
\begin{tabular}{lcccccc}
\toprule
 & & & \multicolumn{2}{c}{AUROC} & \multicolumn{2}{c}{Wrong, by FARO} \\
\cmidrule(lr){4-5}\cmidrule(lr){6-7}
Model appeared certain by & Answers & Wrong & FARO & Token prob. & Safest & Riskiest \\
\midrule
Stated confidence of 100 & 276 & 53\% & \textbf{0.814} & 0.743 & 19\% & 87\% \\
Average token probability 90\% or more & 330 & 50\% & \textbf{0.798} & 0.622 & 20\% & 85\% \\
Same meaning in all ten samples & 119 & 49\% & \textbf{0.804} & 0.627 & 14\% & 83\% \\
\bottomrule
\end{tabular}
\end{table}

The errors that most need catching are the ones a model makes with confidence, and they
are common. When asked how sure it was, the model said 95 or 100 out of 100 for 1,261 of
the 1,429 answers, and more than half of the answers it rated 100 were wrong. Repeated
sampling does not solve the problem. When all ten samples had the same meaning, the
answer was still wrong 49 percent of the time, because the model simply repeats a
mistake it is sure of.

FARO still detects many of these errors. Table~\ref{tab:confident} shows three groups of
answers on which the model appeared certain. FARO scores 0.814, 0.798 and 0.804 on the
three groups, close to its overall score of 0.830, while token probabilities score
between 0.622 and 0.743. The lead is above zero in every group. Among the answers that
the model repeated in all ten samples, FARO leads by 0.177 (0.073 to 0.281): the 29
answers it rated riskiest were wrong 83 percent of the time, and the 29 it rated safest
were wrong 14 percent of the time. Part of the gap in the second group is to be
expected, since choosing answers by their token probability leaves that baseline less
to work with, but this does not apply to the other two.

FARO also outperforms sampling as a general method. Across the 473 of 500 sampled
questions with a clear mark, agreement between ten answers scores 0.721 and FARO scores
0.827 (difference 0.106, 0.057 to 0.155), while needing only one answer instead of ten.

\subsection{Answers the model did not write}
\label{sec:typed}

FARO was trained on answers that the model wrote itself. It might therefore have
learned to recognize something about the act of answering, such as hesitation, or it
might respond to the content of the answer. These possibilities can be
told apart by giving the model answers that it did not write.

For each of the 1,500 validation questions we took two ready-made answers, the known
right answer and one of the wrong exam options. We placed each in the conversation as
though the model had just given it, and FARO read both. If FARO only recognized how the
model behaves when it writes an answer, it would not be able to separate them.

FARO separated them with a score of 0.732 (0.717 to 0.746), compared with 0.560 for the
trained token probabilities. It did best on questions that the model could answer
itself, where it scored 0.876, and less well on questions the model had got wrong, where
it scored 0.672. The same test on science questions gave 0.955, with the wrong answer
rated as riskier 98 percent of the time. FARO therefore responds to the answer itself.
Both answers belonged to the same question, so a hard or unfamiliar topic cannot explain the
result. FARO may be reading how well an answer fits its question, given what the model
knows, which would explain why it works best on topics the model knows. Whether one model
could check answers written by another, or by a person, remains to be tested.

\subsection{Comparison with AI judges}
\label{sec:judge}

\begin{table}[t]
\centering\small
\caption{FARO against judges that do not see the known answer, on the 1,429
validation answers. The last column is the gain from adding FARO to the judge, with
both scores standardized and weighted equally.}
\label{tab:judge}
\begin{tabular}{lccc}
\toprule
Judge & AUROC & FARO minus judge & Gain from adding FARO \\
\midrule
Same model, new conversation & 0.745 & $+0.085$ ($+0.061$ to $+0.108$) & $+0.071$ ($+0.058$ to $+0.083$) \\
Same model, same conversation & 0.759 & $+0.071$ ($+0.050$ to $+0.092$) & $+0.057$ ($+0.045$ to $+0.069$) \\
gpt-oss-20b & \textbf{0.853} & $-0.023$ ($-0.047$ to $+0.002$) & $+0.026$ ($+0.013$ to $+0.040$) \\
\bottomrule
\end{tabular}
\end{table}

Since FARO can assess an answer that it is given, the natural comparison is with a
language model asked to do the same job (Table~\ref{tab:judge}). When Qwen is asked
directly whether its answer is correct, it scores 0.745 or 0.759 depending on how the
question is put, and FARO leads both. The model's activations therefore hold more
information about its errors than the model reports when asked.

The strongest judge is gpt-oss-20b, a much larger model that reasons before it replies.
It scores 0.853, which is 0.023 ahead of FARO, although the interval for that difference
includes zero. The best result comes from using the two together: adding FARO raises the
judge to 0.879 (0.861 to 0.898), so FARO contributes information that the judge does not
have. FARO is also far cheaper, since it needs no second model, whereas the judge took
1.25 seconds per question even when run in bulk. Two features of the comparison should be
kept in mind. The judge model also marked the answers, which may favor it, and FARO was
trained on marked answers, which the judges were not.

\subsection{Beyond medicine}
\label{sec:transfer}

\begin{figure}[t]
\centering
\includegraphics[width=0.9\linewidth]{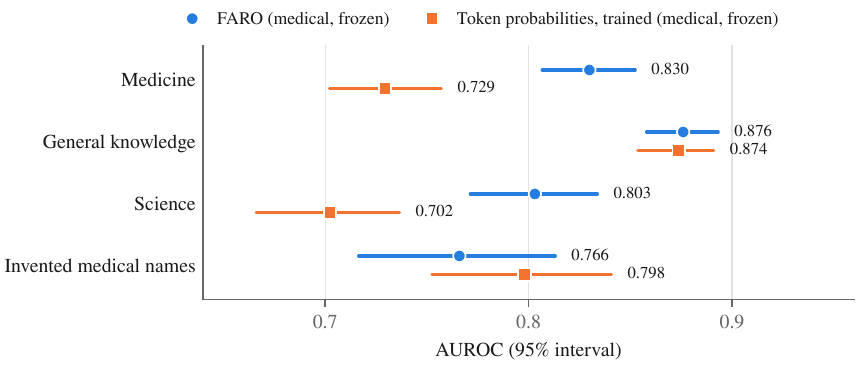}
\caption{The medical FARO and the medical token-probability baseline, both applied
unchanged to other subjects. For invented names the task is to separate made-up
answers about names that do not exist from answers about real ones. For the
others it is to separate wrong answers from right ones.}
\label{fig:transfer}
\end{figure}

To see whether FARO is limited to medicine, we applied the medical detector without any
refitting to 1,484 general knowledge answers from TriviaQA \citep{joshi2017triviaqa} and
975 science answers from SciQ \citep{welbl2017sciq}, again with the options removed
(Figure~\ref{fig:transfer}).

FARO carried over to both subjects. On science it scored 0.803 and the token
probabilities 0.702, a lead as large as the one in medicine ($+0.101$, 0.066 to 0.138). On
general knowledge it scored 0.876, which is higher than its score in medicine. Token
probabilities are unusually informative on this kind of question, scoring 0.874, so the
two methods are level ($+0.002$, $-0.017$ to 0.023). A medical classifier that sees only
the text scored 0.522 and 0.568 on the two subjects, which shows that FARO is not simply
recognizing medical wording.

Performance on a new subject improves further when examples from it are added to the
training set. With about 3,000 general knowledge answers added, FARO's score on that
subject rose from 0.876 to 0.915, ahead of the baseline by 0.041 (0.025 to 0.059), while its
score in medicine fell by only 0.004. The benefit was specific to the subject added: on
the subject left out, the gains were only 0.005 and 0.008, with intervals that include
zero. FARO's percentages carry over less well than its ranking and should be rescaled for
each new subject (Appendix~\ref{app:transfer}).

\subsection{Written answers and multiple choice}
\label{sec:mc}

\begin{table}[t]
\centering\small
\caption{The same 1,429 validation questions in two formats. In the
multiple-choice version the model picks a letter and FARO reads just before it.}
\label{tab:mc}
\begin{tabular}{lcccc}
\toprule
Format & Wrong & FARO & Token prob., trained & FARO's lead (95\% interval) \\
\midrule
Written & 69.4\% & 0.830 & 0.729 & $+0.100$ ($+0.074$ to $+0.128$) \\
Multiple choice & 34.5\% & 0.779 & 0.765 & $+0.014$ ($+0.002$ to $+0.026$) \\
\bottomrule
\end{tabular}
\end{table}

Medical benchmarks are often multiple choice, and a study limited to that format would
have missed most of FARO's benefit. When the same questions were asked with their options
and FARO was read just before the answer, its lead was 0.014 (Table~\ref{tab:mc}). In our
earlier development work on 18,000 multiple-choice practice questions, the detector and
the token probabilities were almost level, at 0.756 and 0.754, and more complex detectors added
less than 0.01.

One likely reason is that in multiple choice the probability of a single letter already
summarizes the model's preference, whereas a written answer spreads its uncertainty over
several tokens and many valid phrasings. The position of the reading also differs between
the two formats, and we have not separated the two effects. In either case, detectors of
this kind should be evaluated on written answers, since that is the form in which people
usually meet them.

\subsection{Names that do not exist}
\label{sec:invented}

Finally, we asked the model about drugs and conditions that do not exist. We wrote 200 such
questions, each matched to a question of the same form about a real drug or condition, and
checked that none of the invented names appeared in Europe PMC or Wikipedia. The model was
asked for a short answer and made one up for 197 of the 200. It reported, for example, that
the invented Stavska disease is caused by mutations in a gene called STAV1.

FARO's risk rose sharply on these answers, to a median of 63.5 percent, compared with 26.7
percent for real names that were answered correctly. At separating the made-up answers from
answers about real names, it scored 0.766, comparable with token probabilities at 0.798
($-0.033$, $-0.087$ to 0.021). Token probabilities were the better signal for diseases named
after invented people, at 0.894 against 0.663. A likely explanation is that FARO responds to
whether an answer fits its question, and a plausible answer about an invented name can fit
well. Whether the model recognizes the name at all may be a separate internal signal
\citep{ferrando2025entity}, and one that could usefully be combined with FARO.

\section{Discussion}

\paragraph{What this offers medicine.}
FARO attaches a risk to every answer at almost no cost. It needs no second model and no
repeated sampling, and it does not change how the model writes. Its main value lies in
confident errors, which the model's own signals tend to miss and which a reader has the
least reason to question.

\paragraph{One signal among several.}
FARO is best seen as an addition to other checks, not a replacement for them. It improved a
stronger judge when the two were combined, and token probabilities helped in places where
FARO was weaker. A system that already reports model confidence, or that uses a second
model as a judge, could add FARO as a further independent reading. It does require access
to the model's activations, which open models provide and hosted services generally do not.

\paragraph{Limitations.}
We studied one 7B model giving answers of ten words or fewer to exam questions, mostly
from one source, so longer text and clinical records remain to be tested. The
answers were marked by a language model, which also supplied the training labels, and a
clinician has yet to check those marks. The main result was confirmed in a
single final test, while the more detailed comparisons rest on validation answers. A low risk makes an error less likely but
does not rule it out, as 28 percent of the answers in FARO's safest fifth were wrong in validation and 38
percent in the final test. FARO is
a research instrument, not a medical device, and its effect on clinical decisions has not
been studied.

\section{Conclusion}

The activations of a language model at the last token of an answer say more about whether
that answer is wrong than its token probabilities, its stated confidence, its agreement
across repeated samples or its own verdict when asked. A single weighted sum is enough to
read this signal. It remains informative when the model is confidently wrong, it gives
percentages close to observed error rates in medicine, it ranks answers well in other
subjects without refitting, and it improves a much larger judge. These results suggest that
a model often holds information about its own errors that its answers do not reveal. Reading
that information is cheap, and it gives those building medical AI an independent signal of
which answers to doubt. The next step is to move to longer text, where a reading at the end
of each sentence could show which claim needs checking.

\section*{Reproducibility statement}

The study used public datasets and openly available model weights, and no patient data. Every
result reported here is produced by a script that reads saved results. The code, the
detector weights and the saved results are available at \url{https://github.com/jlognn/faro}.

\begingroup\small
\bibliographystyle{plainnat}
\bibliography{references}
\endgroup

\appendix

\section{Setup details}
\label{app:setup}

\begin{table}[H]
\centering\small
\caption{Configuration.}
\label{tab:config}
\begin{tabular}{ll}
\toprule
Answering model & Qwen2.5-7B-Instruct, 8-bit, greedy decoding \\
Layers, width & 28, 3,584 \\
FARO reading & output of layer 18 (numbered from 0), last answer token \\
FARO parameters & 3,584 weights, an intercept and two scale numbers \\
Regularization & L2, $C = 3\times10^{-4}$, chosen from five values \\
Probability baseline & boosted trees, average of three random seeds \\
Training answers (right / wrong / unclear) & 1,661 / 4,038 / 301 \\
Validation answers (right / wrong / unclear) & 437 / 992 / 71 \\
Test answers (right / wrong / unclear) & 249 / 762 / 46 \\
Matched to the known answer automatically & 272 training, 71 validation, 37 test \\
Marker and judge & gpt-oss-20b, medium reasoning effort \\
Multiple-choice reading & layer 23, just before the answer letter \\
\bottomrule
\end{tabular}
\end{table}

\paragraph{Instruction to the model.}
``You are answering a medical exam question. Reply with only the answer, as a short
phrase of 10 words or fewer. Do not explain.'' For other subjects ``a medical exam
question'' became ``a question''. On 300 medical questions with the answers held
fixed, this change moved FARO from 0.839 to 0.834, and the two sets of readings
correlated at 0.98.

\paragraph{Question filter.}
A question was dropped if its last sentence pointed at a list of options, asked for
an exception or a true or false statement, or needed an image; if its known answer
combined options or was longer than 12 words; or if it had fewer than four words.
This removed 9,172 of 16,000 training questions and 1,137 of 2,000 validation
questions. To reach 1,500, the validation set was topped up with 637 unused
questions from the MedMCQA training split.

\paragraph{Marking rules.}
The marker was told to mark an answer right if it meant the same as the known
answer or was a more specific correct form of it; unclear if it was a different
answer that would also be correct, or if the question was too garbled to judge; and
wrong otherwise, including answers too vague to show the known answer.

\section{Subgroups}
\label{app:sub}

\begin{table}[H]
\centering\small
\caption{Training answers, each scored by a detector fitted without it. Text only is
the word-count classifier.}
\label{tab:sub}
\begin{tabular}{lccccc}
\toprule
Group & Answers & Wrong & FARO & Token prob. & Text only \\
\midrule
All & 5,699 & 70.9\% & 0.818 & 0.718 & 0.635 \\
Least similar to other questions & 4,316 & 72.0\% & 0.805 & 0.702 & 0.616 \\
Answer wording not seen in training & 5,205 & 72.1\% & 0.814 & 0.709 & 0.624 \\
1 to 2 words & 1,169 & 58.9\% & 0.837 & 0.713 & 0.635 \\
3 to 4 words & 2,658 & 72.3\% & 0.816 & 0.714 & 0.628 \\
5 to 6 words & 1,588 & 76.3\% & 0.793 & 0.683 & 0.617 \\
7 words or more & 284 & 76.4\% & 0.731 & 0.669 & 0.510 \\
MedMCQA & 4,845 & 70.6\% & 0.824 & 0.721 & 0.644 \\
MedQA & 854 & 72.5\% & 0.781 & 0.694 & 0.582 \\
\bottomrule
\end{tabular}
\end{table}

\section{Other subjects}
\label{app:transfer}

\begin{table}[H]
\centering\small
\caption{Mean predicted risk and observed share wrong (percent) in fifths from
safest to riskiest, for the medical detector applied unchanged.}
\label{tab:fifths}
\begin{tabular}{lccccc}
\toprule
Predicted / observed & 1 & 2 & 3 & 4 & 5 \\
\midrule
Medicine, validation & 28 / 28 & 58 / 57 & 77 / 78 & 88 / 88 & 96 / 96 \\
Medicine, final test & 35 / 38 & 65 / 67 & 80 / 84 & 90 / 92 & 96 / 96 \\
General knowledge & 11 / 4 & 30 / 18 & 54 / 43 & 77 / 68 & 93 / 92 \\
Science & 10 / 4 & 23 / 10 & 40 / 22 & 61 / 33 & 85 / 65 \\

\bottomrule
\end{tabular}
\end{table}

\end{document}